\documentclass[10pt,twocolumn]{article}
\usepackage[letterpaper,margin=0.72in,columnsep=0.26in]{geometry}
\usepackage[T1]{fontenc}
\usepackage[utf8]{inputenc}
\usepackage{lmodern,microtype}
\usepackage{amsmath,amssymb,mathtools}
\usepackage{graphicx,booktabs,array,multirow,tabularx}
\usepackage{xcolor,tikz}
\usetikzlibrary{arrows.meta,positioning,fit,calc}
\usepackage[numbers,sort&compress]{natbib}
\usepackage{enumitem}
\usepackage{float}

\usepackage{graphicx}
\usepackage{eso-pic}

\usepackage{subcaption}

\usepackage{placeins}

\usepackage{cuted}
\usepackage{caption}
\usepackage{caption}
\usepackage{fancyhdr,flafter}
\usepackage{hyperref}
\hypersetup{colorlinks=true,linkcolor=blue!45!black,citecolor=blue!45!black,urlcolor=blue!45!black,pdftitle={EffectVLA: Grounding Action Representations through Effect Prediction}}
\setlist[itemize]{leftmargin=*,nosep,topsep=3pt}
\newif\ifdraft
\drafttrue
\newcommand{\method}{EffectVLA}
\newcommand{\base}{\ensuremath{\pi_{0.5}}}

\newcommand{\paperauthors}{
    Menglin Zou$^{1}$,
    Zhirui Sun$^{1,2}$,
    Qin Wan$^{2}$,
    Xuetao Xing$^{1,\dagger}$,
    Huaxia Xia$^{1}$
}

\newcommand{\paperaffiliation}{
    $^{1}$Linkerbot \quad
    $^{2}$Tsinghua University
}

\begin{document}

\AddToShipoutPictureFG*{%
    \AtPageUpperLeft{%
        \put(50,-25){%
            \includegraphics[height=0.65cm]{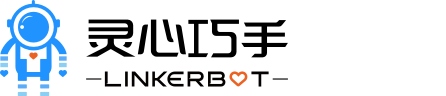}%
        }%
    }%
}

\twocolumn[{
\begin{center}
{\LARGE\bfseries EffectVLA: Grounding Action Representations through Effect Prediction\par}
\vspace{11pt}
{\normalsize\paperauthors\par}
\vspace{3pt}
{\small\paperaffiliation\par}
\vspace{11pt}
\begin{minipage}{0.94\textwidth}
\small
\textbf{Abstract.}
Recent vision-language-action (VLA) models leverage future prediction to enhance robotic manipulation. However, many existing approaches predict future observations from vision-language representations, leaving the relationship between actions and the resulting environmental changes largely implicit. We introduce EffectVLA, a framework that grounds action representations through action-conditioned effect prediction. Rather than directly predicting future observations, EffectVLA predicts action-induced changes in latent visual space from the internal representations of the action expert, explicitly connecting action generation with its observable consequences. This auxiliary objective requires no additional computation during inference. We further extend EffectVLA to high-dimensional dexterous manipulation through structured bimanual action representations and paired action refinement. Experiments on LIBERO, LIBERO-Plus, and DexJoCo demonstrate competitive performance, with improvements across multiple generalization and dexterous manipulation settings.
\end{minipage}
\end{center}
\vspace{8pt}
}]

\begingroup
\renewcommand{\thefootnote}{\fnsymbol{footnote}}
\footnotetext[2]{Corresponding author: 
\texttt{xuetao@linkerbot.cn}}
\endgroup

\section{Introduction}
Language-conditioned robotic manipulation requires selecting actions that produce goal-directed changes in the environment. Vision-language-action (VLA) models learn to predict robot actions from visual observations and language instructions~\citep{rt2,openvla,pi0,pi05}. While imitation learning trains these models to reproduce demonstrated actions, it does not explicitly require their internal action representations to encode the resulting changes in the environment. We investigate whether predicting action-induced visual changes from these representations can provide an additional learning signal.

Our focus is the visual change associated with a demonstrated action, rather than future prediction as an end in itself. Each demonstration pairs an action chunk with observations before and after its execution. The current observation and demonstrated chunk together condition a prediction of the resulting visual-feature change. Action-conditioned future prediction is already studied in world models and action-generation systems~\citep{vjepa2,vlda}. The distinction we examine is where that prediction is learned: directly from intermediate states of the policy's action expert, with predicted effects serving only as a training objective.

We introduce \method{}, a framework that grounds action representations through action-conditioned effect prediction. Specifically, we introduce an effect prediction head that operates directly on the intermediate hidden states of the action expert, predicting the changes between the visual features of current and post-action observations extracted by a frozen DINOv2 encoder~\cite{dinov2}. By jointly optimizing action generation and effect prediction, \method{} encourages the action expert to capture not only how actions are executed but also what changes they induce in the environment. The effect prediction head is used exclusively during training, preserving the original policy inference process without introducing additional computational overhead.

For high-dimensional bimanual control, we additionally organize actions by hand and physical time. Each hand uses the pretrained action interface; the two streams are interleaved and augmented with \emph{Hand Identity} embeddings. A \emph{Paired Action Refinement} (PAR) module then combines the two hands' hidden states and preliminary predictions at the same physical time to predict a residual correction. 

We extensively evaluate \method{} on LIBERO, LIBERO-Plus, and DexJoCo, covering general robotic manipulation, robustness to distribution shifts, and high-dimensional dexterous control. On LIBERO, \method{} achieves an average success rate of 97.8\%, outperforming the \base{} baseline. On LIBERO-Plus, \method{} demonstrates improved generalization under both supervised fine-tuning and zero-shot transfer settings. Furthermore, experiments on DexJoCo show superior performance over competing baselines across multiple single-arm and bimanual manipulation tasks. These results demonstrate the effectiveness of \method{} in learning generalizable and coordinated robotic policies.

Our main contributions are summarized as follows:
\begin{itemize}
    \item \textbf{Action Effect Prediction.}
    We propose an action-conditioned effect prediction framework
    that directly supervises the internal representations of the
    action expert with observable environmental changes, without
    introducing additional computational overhead during inference.

    \item \textbf{Structured Bimanual Action Modeling.}
    We introduce a structured bimanual action representation
    and a Paired Action Refinement (PAR) mechanism to explicitly
    model cross-hand dependencies while preserving compatibility
    with the pretrained action interface.

    \item \textbf{Extensive Experimental Evaluation.}
    We demonstrate the effectiveness of EffectVLA on LIBERO,
    LIBERO-Plus, and DexJoCo, outperforming competing baselines
    across multiple settings in general robotic manipulation,
    robustness to distribution shifts, and high-dimensional
    dexterous control.
\end{itemize}

\section{Related Work}

\paragraph{Vision-Language-Action Models.}
Vision-language-action (VLA) models leverage large-scale multimodal pretraining to connect semantic understanding with robotic control. RT-2~\cite{rt2} transfers knowledge from web-scale vision-language data to robotic manipulation, while OpenVLA~\cite{openvla} provides an open framework for general-purpose robotic policies. Action-chunking and generative approaches, including ACT~\cite{act} and Diffusion Policy~\cite{diffusionpolicy}, have further advanced continuous action modeling. More recently, $\pi_0$~\cite{pi0} and \base{}~\cite{pi05} incorporate flow matching~\cite{flowmatching} into VLA architectures for continuous action generation. While these methods have demonstrated strong manipulation capabilities, imitation objectives do not explicitly constrain internal action representations to encode the environmental changes resulting from executed actions. Building on flow-based VLA architectures, \method{} introduces action-effect prediction as an auxiliary objective to provide such supervision.

\paragraph{Future Prediction for Robotic Manipulation.}
Predictive modeling has been widely explored to improve visual representations and robotic control. I-JEPA~\cite{ijepa} establishes a foundation for predictive representation learning in latent space. GR-1~\cite{gr1} and GR-2~\cite{gr2} integrate video prediction with action learning, while Seer~\cite{seer} combines visual foresight with inverse dynamics. WorldVLA~\cite{worldvla} jointly models actions and future observations through autoregressive generation. More recent approaches explore compact predictive representations. FoMoVLA~\cite{fomovla} combines future feature prediction with point-trajectory supervision, while PLaW-VLA~\cite{plawvla} models future latent states to guide action generation. V-JEPA 2-AC~\cite{vjepa2} further demonstrates action-conditioned latent prediction for robotic planning. Unlike methods that use predicted future representations to guide action generation or planning, \method{} uses observed visual changes as an auxiliary supervision signal for the action expert. The resulting effect predictor is used only during training and does not participate in policy inference.

\paragraph{Action Representation Learning.}
Representation alignment offers a means of incorporating pretrained knowledge into generative models. REPA~\cite{repa} aligns intermediate representations of diffusion and flow-based generators with pretrained visual features. In robotic learning, LARA~\cite{lara} aligns latent-action representations with VLA features through jointly learned forward dynamics. VLDA~\cite{vlda} learns compact state-transition representations that guide action generation, while related approaches explore future-representation supervision for policy learning~\cite{rafvla,worldmodeling}. Representation-aligned tactile grounding~\cite{tactilegrounding} further demonstrates that predicting future tactile representations from intermediate action-expert features can provide supervision for contact-rich manipulation. Motivated by these developments, \method{} focuses on visually observable action effects. Specifically, we supervise intermediate action-expert representations by predicting the difference between spatial features of current and post-action observations extracted by a frozen DINOv2 encoder~\cite{dinov2}. Unlike approaches that use predicted state transitions as inputs to action generation, our effect prediction serves exclusively as a training objective, directly associating action representations with their observed visual consequences.

\paragraph{Bimanual Dexterous Manipulation.}
High-dimensional dexterous manipulation requires action representations that accommodate multiple hands while capturing their coordination. Ego-Pi~\cite{egopi} introduces a token-based bimanual action formulation that preserves compatibility with pretrained action projections. Coordi-Pi~\cite{coordipi} further incorporates structured action tokenization, hand identity embeddings, and temporal information to improve bimanual coordination. Building on these representations, \method{} introduces Paired Action Refinement (PAR) to explicitly model interactions between the two hands. Inspired by residual learning~\cite{resnet,residualpolicy}, PAR combines information from both hands at corresponding physical timesteps to predict paired residual corrections to the preliminary flow predictions. This design provides an additional mechanism for coordinated bimanual action generation while retaining the pretrained action interface.
\section{EffectVLA}
\label{sec:method}

\begin{figure*}[t]
\centering
\includegraphics[width=0.8\textwidth]{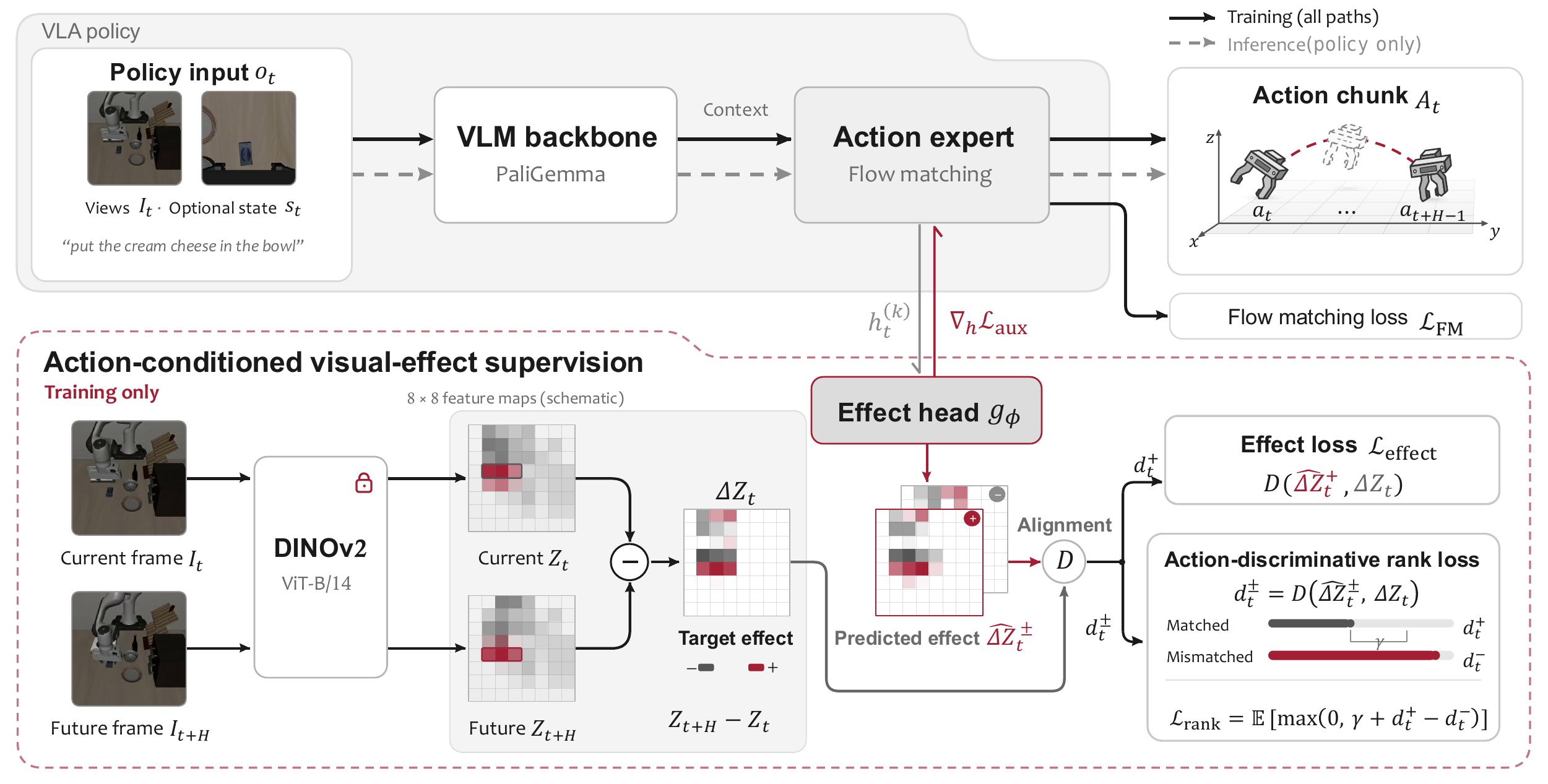}
\captionsetup{font=footnotesize}
\caption{\textbf{Overview of EffectVLA.}
The VLA policy generates action chunks through a flow-based action expert. During training, intermediate action-expert representations are mapped to spatial visual-effect predictions, supervised by the differences between current and post-action features extracted using a frozen DINOv2 encoder. An additional action-discriminative ranking loss encourages predicted effects to align more closely with matched actions than with mismatched actions. Both effect prediction objectives are used exclusively during training, leaving the underlying VLA policy inference unchanged.}
\label{fig:architecture}
\end{figure*}

Our key insight is that action representations should encode not only the actions to be executed, but also their observable effects on the environment. To this end, we introduce \method{}, which grounds the internal representations of a flow-based VLA policy through action-conditioned effect prediction. As illustrated in Figure~\ref{fig:architecture}, \method{} predicts changes in latent visual features from intermediate action-expert representations. The predicted effects are supervised by observed visual changes, together with an action-discriminative ranking objective that encourages consistency between actions and their corresponding effects. These objectives are applied only during training, introducing no additional computation for effect prediction during inference. We further extend \method{} to high-dimensional dexterous manipulation through structured bimanual action modeling and paired action refinement.

\subsection{Flow-Based Action Generation}

We consider a language-conditioned robotic policy that models
the conditional action distribution
$p_\theta(\mathbf{A}_t \mid \mathbf{o}_t)$,
where $\mathbf{o}_t=(I_t,\ell,\mathbf{s}_t)$ consists of
the current visual observations $I_t$, language instruction
$\ell$, and optional proprioceptive state $\mathbf{s}_t$.
The action chunk is defined as
$\mathbf{A}_t=(\mathbf{a}_t,\ldots,\mathbf{a}_{t+H-1})
\in\mathbb{R}^{H\times d_a}$,
where $H$ and $d_a$ denote the action horizon and
action dimension, respectively.

Building upon $\pi_0$ and \base{}~\cite{pi0,pi05},
\method{} adopts PaliGemma~\cite{beyer2024paligemma}
as its vision-language backbone, which integrates a
SigLIP vision encoder with a Gemma-2B language model.
A dedicated Gemma-based action expert generates continuous
action sequences via conditional flow matching, leveraging
the multimodal representations of the vision-language backbone.

Given a demonstrated action chunk $\mathbf{A}_t$ and
Gaussian noise
$\boldsymbol{\epsilon}\sim\mathcal{N}(\mathbf{0},\mathbf{I})$,
we construct a noisy action chunk and its target velocity as
\begin{align}
 \mathbf{A}_t^\tau
 &= (1-\tau)\mathbf{A}_t+\tau\boldsymbol{\epsilon},\\
 \mathbf{u}_t
 &= \boldsymbol{\epsilon}-\mathbf{A}_t,
\end{align}
where $\tau\in[0,1]$ denotes the flow-matching timestep,
with $\tau=0$ corresponding to clean actions and $\tau=1$
to Gaussian noise. The action expert learns a conditional
velocity field by minimizing the flow-matching objective:
\begin{equation}
 \mathcal{L}_{\mathrm{FM}}(\theta)
 =
 \mathbb{E}_{\mathcal{D},\tau,\boldsymbol{\epsilon}}
 \left[
 \left\|
 \mathbf{v}_\theta(\mathbf{A}_t^\tau,\tau,\mathbf{o}_t)
 -\mathbf{u}_t
 \right\|^2
 \right],
 \label{eq:flow}
\end{equation}
where $\mathcal{D}$ denotes the demonstration dataset.
In practice, the squared error is averaged over the
action horizon and action dimensions.

While flow matching directly supervises action generation,
it does not explicitly constrain action representations
to encode the environmental effects of demonstrated actions.
\method{} addresses this limitation by introducing an
auxiliary predictive objective that grounds the intermediate
representations of the action expert in observable
environmental changes.

\subsection{Action-Conditioned Effect Prediction}

Predicting future observations in pixel space requires
modeling fine-grained visual details that may be irrelevant
to robotic manipulation. Even in latent space, predicting
absolute future representations involves modeling both
action-related changes and static scene content.
Instead, we predict action effects in a semantic latent
space, focusing on observable changes associated with
robot actions.

Given a camera image $I_t$ at timestep $t$, we extract
spatial visual features using a frozen DINOv2 encoder
$E$~\cite{dinov2}:
\begin{equation}
 \mathbf{Z}_t =
 \operatorname{Norm}\left(P(E(I_t))\right)
 \in \mathbb{R}^{N\times D},
 \label{eq:visual_feature}
\end{equation}
where $P$ denotes spatial average pooling and
$\operatorname{Norm}$ denotes token-wise $\ell_2$
normalization. $N$ and $D$ denote the number of spatial
tokens and the feature dimension, respectively.

We use DINOv2 ViT-B/14 with an input resolution of
$224\times224$. The resulting $16\times16$ patch features
are average-pooled into an $8\times8$ spatial grid,
yielding $N=64$ spatial tokens with feature dimension
$D=768$. Both current and post-action images undergo
consistent preprocessing to ensure spatial consistency
when computing feature differences.

Given the corresponding post-action image $I_{t+H}$,
we define the action effect target as
\begin{equation}
 \Delta\mathbf{Z}_t =
 \mathbf{Z}_{t+H}-\mathbf{Z}_t,
 \label{eq:target}
\end{equation}
where $H$ is the action horizon. This difference-based
formulation reduces the contribution of unchanged scene
content while emphasizing observable changes associated
with demonstrated actions. Preserving the spatial
structure of visual features allows the effect target
to capture localized changes associated with object
interactions and robot motion, without requiring
pixel-level reconstruction.

To ground action representations in their observable
effects, we introduce a lightweight effect predictor
$g_\phi$ that predicts spatial feature changes from
the intermediate hidden states of the action expert:
\begin{equation}
 \widehat{\Delta\mathbf{Z}}_t
 =
 g_\phi(\mathbf{h}_t^{(k)})
 \in \mathbb{R}^{N\times D},
 \label{eq:effect_prediction}
\end{equation}
where $\mathbf{h}_t^{(k)}$ denotes the action-token
hidden states extracted from the $k$-th transformer
block of the action expert, and $\phi$ denotes the
trainable parameters of the effect predictor.
The predictor operates exclusively on action-expert
representations, without directly accessing current
or post-action DINOv2 features, which are used solely
to construct the supervision target.

We supervise effect prediction using a combination of
token-averaged squared Euclidean distance and cosine
distance:
\begin{equation}
 \begin{aligned}
 \mathcal{L}_{\mathrm{effect},t}
 &=
 \frac{\alpha}{N}
 \left\|
 \widehat{\Delta\mathbf{Z}}_t-\Delta\mathbf{Z}_t
 \right\|_F^2\\
 &\quad+
 \beta\left(
 1-\operatorname{CosSim}
 \left(
 \widehat{\Delta\mathbf{Z}}_t,\Delta\mathbf{Z}_t
 \right)
 \right),
 \end{aligned}
 \label{eq:effectloss}
\end{equation}
where $\alpha$ and $\beta$ balance the two loss terms,
$\|\cdot\|_F$ denotes the Frobenius norm, and
$\operatorname{CosSim}$ denotes cosine similarity
computed over the flattened spatial representations.

The squared Euclidean distance penalizes discrepancies between predicted and observed feature changes, while the cosine distance encourages directional consistency in the latent space. The training loss $\mathcal{L}_{\mathrm{effect}}$ is obtained by averaging over valid observation pairs. Effect predictions are conditioned on low-noise action inputs, as described in Section~\ref{sec:low-noise}.

Through this auxiliary objective, the action expert
is explicitly encouraged to encode the observable
effects of demonstrated actions within its internal
representations, without requiring additional predictive
computation during policy inference.

\subsection{Action-Discriminative Effect Supervision}
\label{sec:action-discriminative}

Although the effect predictor receives action-conditioned
representations, it may still rely on contextual correlations
between observations, language instructions, and future
outcomes, rather than fully capturing the influence of
specific actions. To encourage action-sensitive effect
prediction, we introduce an action-discriminative supervision
objective based on mismatched action inputs.

Given a demonstrated action chunk $\mathbf{A}_t^+=\mathbf{A}_t$,
we construct a mismatched action chunk $\mathbf{A}_t^-$
sampled from another demonstration, while keeping the
policy context and effect target unchanged. Both action
chunks are processed by the shared action expert and
effect predictor using the same auxiliary timestep and
Gaussian noise realization:
\begin{equation}
 \widehat{\Delta\mathbf{Z}}_t^{\pm}
 =
 g_\phi(\mathbf{h}_t^{(k,\pm)}),
 \label{eq:rank_prediction}
\end{equation}
where $\mathbf{h}_t^{(k,\pm)}$ denotes the corresponding
action-expert representations for the positive and
mismatched action inputs.

Let $d_t^+$ and $d_t^-$ denote the distances between the respective predictions and the same observed effect target, computed using the effect distance defined in Eq.~\ref{eq:effectloss}. We impose a margin-based ranking objective:
\begin{equation}
 \mathcal{L}_{\mathrm{rank}}
 =
 \mathbb{E}\left[
 \max(0,\gamma+d_t^+-d_t^-)
 \right],
 \label{eq:ranking}
\end{equation}
where $\gamma>0$ is the ranking margin, enforcing a minimum separation between positive and negative effect distances. Specifically, the objective encourages $d_t^- \geq d_t^+ + \gamma$, ensuring that predictions conditioned on matched actions are closer to the observed effect than those conditioned on mismatched actions.

This objective encourages the effect prediction conditioned
on the demonstrated action to be closer to the observed
outcome than that conditioned on a mismatched action,
promoting sensitivity to action-specific information
beyond the shared observation and language context.

\begin{figure*}[t]
    \centering
    \includegraphics[width=0.65\textwidth]{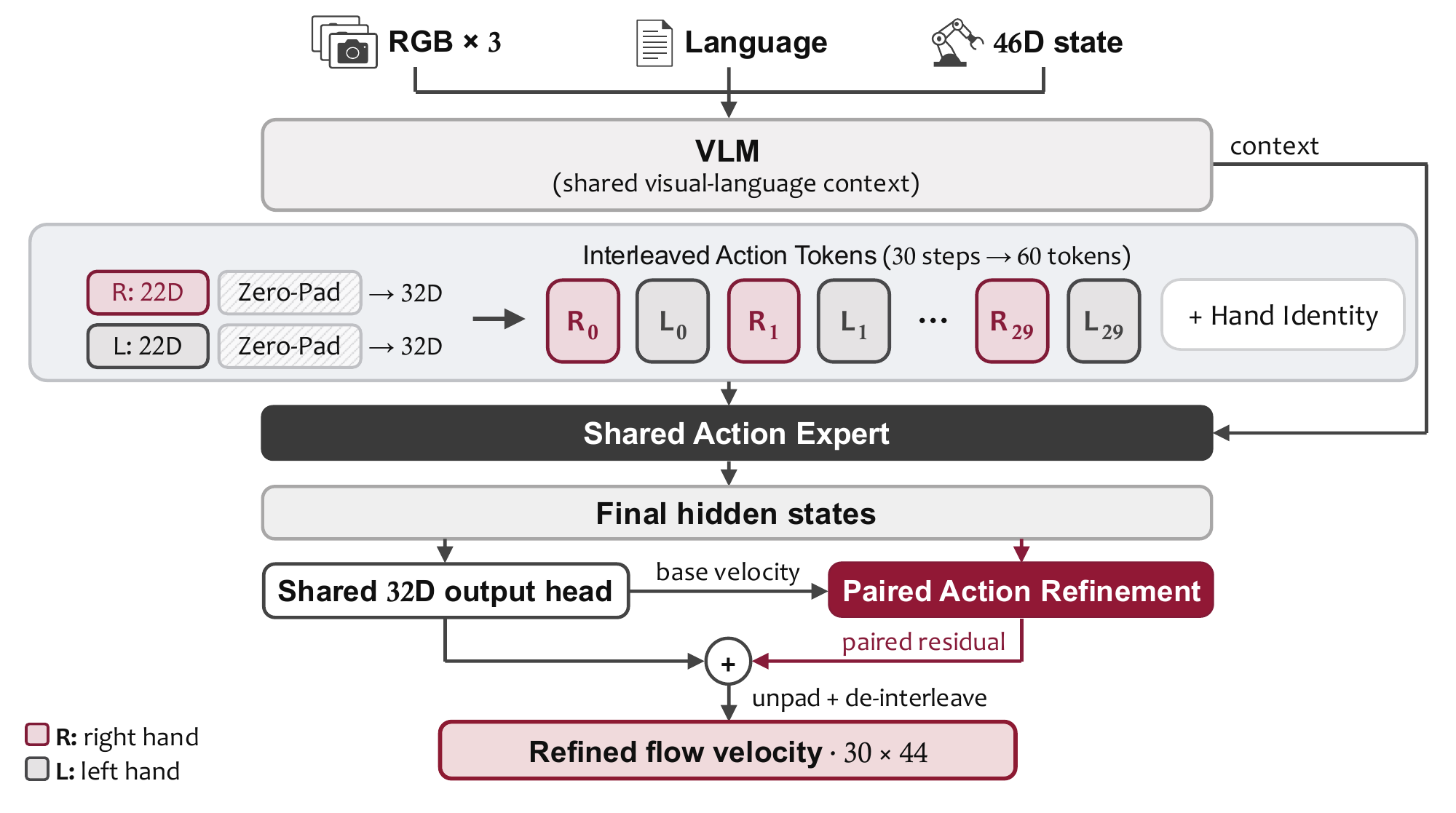}
    \caption{\footnotesize
    \textbf{Overview of structured bimanual action modeling and Paired Action Refinement (PAR).}
    Each hand's 22-dimensional actions are zero-padded to 32 dimensions and arranged as interleaved tokens with hand-identity embeddings.
    A shared action expert jointly processes both hands, while PAR uses their hidden representations and preliminary flow velocities to predict paired residual corrections.
    The refined outputs are then restored to the original 44-dimensional bimanual action space.
    }
    \label{fig:figure2}
\end{figure*}

\subsection{High-Dimensional Bimanual Action Modeling}
\label{sec:bimanual}

High-DoF dexterous manipulation introduces substantial
challenges for action representation learning, particularly
in bimanual settings where coordinating two hands leads
to a highly dimensional action space. Directly modeling
such actions as a single vector can make policy learning
more difficult and obscure the structural relationships
between the two hands. To address this challenge, we
introduce a structured bimanual action representation
with interleaved per-hand tokens and a Paired Action
Refinement (PAR) module for explicit cross-hand
coordination.

\paragraph{Interleaved action representation.}

Following prior work on bimanual dexterous control
~\citep{egopi,coordipi}, we represent the two hands as
separate action tokens and arrange them in an interleaved
sequence:
\begin{equation}
(\mathbf{q}_0^R,\mathbf{q}_0^L,
\mathbf{q}_1^R,\mathbf{q}_1^L,\ldots,
\mathbf{q}_{H-1}^R,\mathbf{q}_{H-1}^L).
\label{eq:interleave}
\end{equation}

Each per-hand action is padded to the input dimensionality
$d_p$ expected by the pretrained action projection.
Both hands share the same pretrained projection weights,
while learnable hand-identity embeddings distinguish
their respective tokens. This representation produces
$2H$ action tokens for an $H$-step physical action chunk,
allowing the action expert to jointly model both hands
through its existing attention mechanism without
modifying the pretrained projection dimensions.

\paragraph{Paired Action Refinement.}

Although interleaved tokens enable cross-hand information exchange within the action expert, the shared output projection still predicts each hand's flow velocity independently. We therefore introduce Paired Action Refinement (PAR) to explicitly incorporate cross-hand information into action prediction. The overall architecture of PAR is illustrated in Fig.~\ref{fig:figure2}.

At each physical timestep $t$, let $\mathbf{h}_t^R$ and $\mathbf{h}_t^L$ denote the final action-expert hidden representations of the two hands. The shared output projection first produces preliminary flow velocities:

\begin{equation}
\widetilde{\mathbf v}_t^s
=
\mathbf m\odot
\left(
W_{\mathrm{out}}\mathbf h_t^s+
\mathbf b_{\mathrm{out}}
\right),
\qquad s\in\{R,L\},
\label{eq:preliminary_velocity}
\end{equation}

where $\mathbf m\in\{0,1\}^{d_p}$ is a binary mask that retains valid action coordinates and removes padded dimensions.

PAR jointly processes the two hands' hidden representations and preliminary flow velocities:

\begin{equation}
\mathbf r_t=
\operatorname{Concat}
\left(
\operatorname{LN}(\mathbf h_t^R),
\operatorname{LN}(\mathbf h_t^L),
\widetilde{\mathbf v}_t^R,
\widetilde{\mathbf v}_t^L
\right).
\end{equation}

A shared MLP predicts paired residual corrections:

\begin{equation}
\begin{bmatrix}
\Delta\mathbf v_t^R\\
\Delta\mathbf v_t^L
\end{bmatrix}
=
f_\psi(\mathbf r_t),
\label{eq:par}
\end{equation}

where $f_\psi$ denotes the PAR network.

The final flow velocities are obtained by adding the predicted corrections:

\begin{equation}
\mathbf v_t^s=
\mathbf m\odot
\left(
\widetilde{\mathbf v}_t^s+
\Delta\mathbf v_t^s
\right),
\qquad s\in\{R,L\}.
\label{eq:par_output}
\end{equation}

The final linear layer of $f_\psi$ is initialized to zero, preserving the original action predictions at initialization. PAR operates separately across physical timesteps while jointly processing the two hands within each timestep, with temporal context already captured by the action expert. Its outputs represent normalized flow-space velocities rather than physical joint velocities.

After refinement, padded coordinates are removed and the two per-hand outputs are restored to the original bimanual action ordering. PAR remains active throughout action sampling.





\section{Training Details}

\subsection{Auxiliary Effect-Prediction Pathway}
\label{sec:low-noise}

During training, we construct a low-noise auxiliary action input to preserve action-specific information for effect prediction:
\begin{equation}
\begin{aligned}
 \tau_e &\sim \mathcal{U}(0,\tau_{\max}),\\
 \mathbf{A}_t^{\tau_e}
 &=(1-\tau_e)\mathbf{A}_t
   +\tau_e\boldsymbol{\epsilon},
\end{aligned}
\label{eq:effectinput}
\end{equation}
where $\tau_{\max}=0.25$ and $\boldsymbol{\epsilon}$ is shared with the flow-matching objective.

The intermediate representations are extracted from the shared action expert:
\begin{equation}
\mathbf{H}_t^{(l)}
=
F_\theta^{(l)}
\left(
\mathbf{A}_t^{\tau_e},
\tau_e;
\operatorname{sg}(\mathcal{C}_t)
\right),
\label{eq:representation}
\end{equation}
where $\mathcal{C}_t$ denotes the cached key-value representations of the policy context, $F_\theta^{(l)}$ denotes the action expert up to its $l$-th transformer block, and $\operatorname{sg}(\cdot)$ denotes stop-gradient. The auxiliary pathway therefore updates the action-expert parameters involved in computing $\mathbf{H}_t^{(l)}$ without propagating auxiliary gradients into the vision-language backbone.

We implement the effect predictor $g_\phi$ as a lightweight spatial-query decoder. The intermediate action representations are projected into a shared embedding space and augmented with learnable temporal embeddings. Learnable spatial queries then aggregate information from the entire action sequence through cross-attention. The resulting representations are refined by a residual MLP and projected into the DINOv2 feature space, producing predictions of shape $\mathbb{R}^{N\times D}$. The decoder only receives action-expert representations; current and post-action DINOv2 features are used exclusively to construct the supervision targets.

\paragraph{Joint optimization.}

We jointly optimize action generation and effect prediction
using the following objective:
\begin{equation}
\mathcal{L}
=
\mathcal{L}_{\mathrm{FM}}
+
\lambda_e\mathcal{L}_{\mathrm{effect}}
+
\lambda_r\mathcal{L}_{\mathrm{rank}},
\label{eq:total}
\end{equation}
where $\lambda_e$ and $\lambda_r$ control the weights
of the auxiliary objectives.

The effect-prediction objectives update the effect decoder and the shared action-expert representations, while the detached policy context prevents auxiliary gradients from reaching the vision-language backbone. In bimanual control, PAR is optimized through the original flow-matching objective, as it operates on the final flow velocities rather than the intermediate representations used for effect prediction.

\paragraph{Policy inference.}

During deployment, \method{} generates action chunks by integrating the learned velocity field from Gaussian noise at $\tau=1$ towards clean actions at $\tau=0$. The auxiliary prediction pathway, effect decoder, and frozen DINOv2 target encoder are excluded from inference. For bimanual manipulation, the interleaved action interface, hand-identity embeddings, and PAR remain active during action sampling.

Consequently, effect supervision enhances action representation learning without introducing additional predictive computation during deployment.
\section{Experiments}
\label{sec:experiments}

We evaluate \method\ on three simulation benchmarks: LIBERO \cite{libero}, LIBERO-Plus \cite{liberoplus}, and DexJoCo \cite{dexjoco}. LIBERO measures language-conditioned manipulation, LIBERO-Plus evaluates robustness to controlled distribution shifts, and DexJoCo tests dexterous single-arm and bimanual manipulation.

\subsection{Experimental Setup}

\paragraph{LIBERO.}
We evaluate the four standard 10-task suites: Spatial, Object, Goal, and Long (also referred to as \texttt{LIBERO-10}), comprising 40 tasks in total. Each task is evaluated over 50 episodes, resulting in 2,000 evaluation episodes. We report the mean success rate across the four suites.

\paragraph{LIBERO-Plus.}
LIBERO-Plus contains 10,030 perturbed task instances across seven dimensions: camera viewpoint, robot initial state, language instruction, lighting, background texture, sensor noise, and object layout~\citep{liberoplus}. Following the benchmark protocol, we perform one rollout per instance. We report two settings: supervised fine-tuning (SFT) on LIBERO-Plus demonstrations, and zero-shot transfer from policies trained on the original LIBERO without Plus-specific adaptation.

\paragraph{DexJoCo.}
DexJoCo~\citep{dexjoco} comprises 11 MuJoCo tasks using a Franka Panda arm and Allegro Hand: six single-arm tasks and five bimanual tasks. Each arm uses a 22-dimensional absolute-target action space. We evaluate under \texttt{rand-obj}, which randomizes object placement and table height, and \texttt{rand-full}, which additionally randomizes camera pose, lighting, and tabletop texture. Each task and setting is evaluated over three seeds with 50 episodes per seed.

\subsection{Main Results}

\paragraph{LIBERO.}
We compare \method\ with representative VLA baselines, including OpenVLA~\citep{openvla}, $\pi_0$~\citep{pi0}, $\pi_{0.5}$~\citep{pi05}, OpenVLA-OFT~\citep{openvlaoft}, GR00T-N1.7~\citep{grootn17}, and VLA-JEPA~\citep{vlajepa}. As shown in Table~\ref{tab:libero}, \method\ achieves an average success rate of 97.8\%, outperforming the strongest baseline, VLA-JEPA (97.2\%), by 0.6 percentage points.

\begin{table}[H]
\centering
\caption{\footnotesize LIBERO success rates (\%).}
\label{tab:libero}
\small
\setlength{\tabcolsep}{3pt}
\begin{tabular}{lrrrrr}
\toprule
Method & Spatial & Object & Goal & Long & Avg. \\
\midrule
OpenVLA~\citep{openvla} & 84.7 & 88.4 & 79.2 & 53.7 & 76.5 \\
$\pi_0$~\citep{pi0} & 96.8 & 98.8 & 95.8 & 85.2 & 94.2 \\
$\pi_{0.5}$~\citep{pi05} & \textbf{98.8} & 98.2 & 98.0 & 92.4 & 96.9 \\
OpenVLA-OFT~\citep{openvlaoft} & 97.6 & 98.4 & 97.9 & 94.5 & 97.1 \\
GR00T-N1.7~\citep{grootn17} & 97.7 & 98.5 & 97.5 & 94.4 & 97.0 \\
VLA-JEPA~\citep{vlajepa} & 96.2 & \textbf{99.6} & 97.2 & \textbf{95.8} & 97.2 \\
\midrule
\textbf{\method\ (Ours)} & 98.6 & 99.4 & \textbf{99.0} & 94.0 & \textbf{97.8} \\
\bottomrule
\end{tabular}
\end{table}

\paragraph{LIBERO-Plus: Supervised Fine-Tuning.}
Since relatively few existing works evaluate supervised fine-tuning on LIBERO-Plus, we reproduce $\pi_0$~\citep{pi0} and $\pi_{0.5}$~\citep{pi05} under the same fine-tuning and evaluation protocol for comparison. As shown in Table~\ref{tab:plus}, \method\ achieves an average success rate of 88.2\%, outperforming the reproduced $\pi_{0.5}$ and $\pi_0$ baselines by 6.1 and 19.4 percentage points.

\begin{table}[H]
\centering
\caption{\footnotesize LIBERO-Plus success rates (\%) after supervised fine-tuning.}
\label{tab:plus}
\setlength{\tabcolsep}{2pt}
\renewcommand{\arraystretch}{1.05}
\resizebox{\columnwidth}{!}{%
\begin{tabular}{lrrrrrrrr}
\toprule
Method & Camera & Robot & Language & Light & Background & Noise & Layout & Avg. \\
\midrule
$\pi_0$~\citep{pi0} & 79.6 & 21.1 & 72.5 & 84.7 & 86.2 & 68.3 & 69.4 & 68.8 \\
$\pi_{0.5}$~\citep{pi05} & 71.6 & 53.5 & \textbf{85.8} & \textbf{95.3} & \textbf{95.7} & 86.2 & \textbf{86.9} & 82.1 \\
\midrule
\textbf{\method} & \textbf{93.9} & \textbf{82.6} & 75.7 & 94.7 & 94.9 & \textbf{95.6} & 80.1 & \textbf{88.2} \\
\bottomrule
\end{tabular}%
}
\end{table}

\paragraph{LIBERO-Plus: Zero-Shot Transfer.}
We compare \method\ with OpenVLA~\citep{openvla}, $\pi_0$~\citep{pi0}, $\pi_{0.5}$~\citep{pi05}, OpenVLA-OFT~\citep{openvlaoft}, ABot-M0~\citep{abotm0}, Cosmos-Policy~\citep{cosmospolicy}, GR00T-N1.7~\citep{grootn17}, and VLA-JEPA~\citep{vlajepa}. Baseline results are taken from official publications or our own reproductions, as applicable. As shown in Table~\ref{tab:plus-zero-shot}, \method\ achieves an average success rate of 86.6\%, outperforming all compared baselines.

\begin{table*}[!t]
\centering
\caption{\small Zero-shot transfer from LIBERO to LIBERO-Plus.
Success rates (\%). Avg. denotes the unweighted mean
across the seven perturbation categories.}
\label{tab:plus-zero-shot}
\scriptsize
\setlength{\tabcolsep}{3pt}
\renewcommand{\arraystretch}{1.0}
\resizebox{0.8\textwidth}{!}{%
\begin{tabular}{l*{8}{c}}
\toprule
Method & Camera & Robot & Language & Light & Background & Noise & Layout & Avg. \\
\midrule
OpenVLA~\citep{openvla} & 0.8 & 3.5 & 23.0 & 8.1 & 34.8 & 15.2 & 28.5 & 16.3 \\
$\pi_0$~\citep{pi0} & 13.8 & 6.0 & 58.8 & 85.0 & 81.4 & 79.0 & 68.9 & 56.1 \\
$\pi_{0.5}$~\citep{pi05} & 70.3 & 73.6 & 82.8 & 95.3 & 94.4 & 86.2 & 86.9 & 84.2 \\
OpenVLA-OFT~\citep{openvlaoft} & 56.4 & 31.9 & 79.5 & 88.7 & 93.3 & 75.8 & 74.2 & 71.4 \\
ABot-M0~\citep{abotm0} & 60.4 & 67.9 & \textbf{86.4} & 96.2 & 91.6 & 86.4 & 82.6 & 81.6 \\
Cosmos-Policy~\citep{cosmospolicy} & \textbf{75.8} & 63.3 & 81.7 & \textbf{96.5} & 88.9 & 92.7 & 82.2 & 83.0 \\
GR00T-N1.7~\citep{grootn17} & 64.4 & 38.4 & 83.9 & 94.9 & 93.7 & 84.4 & 74.9 & 76.4 \\
VLA-JEPA~\citep{vlajepa} & 63.3 & 67.1 & 85.4 & 95.6 & 93.6 & 66.3 & 85.1 & 79.5 \\
\midrule
\textbf{\method\ (Ours)} & 74.3 & \textbf{76.8} & 84.6 & 94.4 & \textbf{94.5} & \textbf{92.8} & \textbf{88.6} & \textbf{86.6} \\
\bottomrule
\end{tabular}%
}
\end{table*}

\paragraph{DexJoCo.}
We compare \method\ with DP-T and DP-C variants of Diffusion Policy~\citep{diffusionpolicy}, ACT~\citep{act}, $\pi_{0.5}$~\citep{pi05}, and GR00T N1.5~\citep{grootn15}. Baseline results are taken from the published DexJoCo comparison and corresponding official model reports. As shown in Tables~\ref{tab:dexjoco_single_arm} and~\ref{tab:dexjoco_bimanual}, \method\ achieves the highest average success rates across both single-arm and bimanual manipulation under both \texttt{rand-obj} and \texttt{rand-full} settings. 

\begin{table*}[t]
\centering
\caption{DexJoCo single-arm results. Success rates (\%); baseline results are quoted from the original DexJoCo paper.}
\label{tab:dexjoco_single_arm}
\small
\setlength{\tabcolsep}{5.2pt}
\renewcommand{\arraystretch}{1.12}
\resizebox{\textwidth}{!}{%
\begin{tabular}{@{}l*{6}{cc}@{}}
\toprule
Task
& \multicolumn{2}{c}{DP-T~\citep{diffusionpolicy}}
& \multicolumn{2}{c}{DP-C~\citep{diffusionpolicy}}
& \multicolumn{2}{c}{ACT~\citep{act}}
& \multicolumn{2}{c}{$\pi_{0.5}$~\citep{pi05}}
& \multicolumn{2}{c}{GR00T N1.5~\citep{grootn15}}
& \multicolumn{2}{c}{\method\ (Ours)} \\
\cmidrule(lr){2-3}\cmidrule(lr){4-5}\cmidrule(lr){6-7}
\cmidrule(lr){8-9}\cmidrule(lr){10-11}\cmidrule(lr){12-13}
& rand-obj & rand-full & rand-obj & rand-full
& rand-obj & rand-full & rand-obj & rand-full
& rand-obj & rand-full & rand-obj & rand-full \\
\midrule
Hammer Nail & 81.3 & 18.7 & 58.7 & 19.3 & 50.0 & 22.7 & 84.7 & 17.3 & 67.3 & \textbf{38.7} & \textbf{86.0} & 22.0 \\
Click Mouse & 62.0 & 25.3 & 74.0 & 34.7 & 61.3 & 48.7 & 64.7 & 54.7 & \textbf{85.3} & \textbf{74.0} & 74.0 & 56.7 \\
Pick Bucket & 83.3 & 58.7 & 70.0 & 68.0 & 64.0 & 36.0 & 84.0 & 78.7 & 72.0 & 69.3 & \textbf{89.3} & \textbf{81.3} \\
Pinch Tongs & 22.7 & 18.7 & \textbf{57.3} & \textbf{28.7} & 31.3 & 23.3 & 24.0 & 18.7 & 12.7 & 5.3 & 38.7 & \textbf{28.7} \\
Fold Glasses & 53.3 & 11.3 & 54.0 & 15.3 & 47.3 & 7.3 & 72.0 & 39.3 & 27.3 & 20.7 & \textbf{74.7} & \textbf{44.7} \\
Water Plant & 84.0 & 56.0 & 63.3 & 54.0 & 47.3 & 52.7 & 88.7 & 75.3 & 72.7 & 66.0 & \textbf{90.7} & \textbf{81.3} \\
\midrule
\textbf{Avg.} & 64.4 & 31.5 & 62.9 & 36.7 & 50.2 & 31.8 & 69.7 & 47.3 & 56.2 & 45.7 & \textbf{75.6} & \textbf{52.5} \\
\bottomrule
\end{tabular}%
}

\end{table*}

\begin{table*}[t]
\centering
\caption{DexJoCo bimanual results. Success rates (\%); baseline results are quoted from the original DexJoCo paper.}
\label{tab:dexjoco_bimanual}
\small
\setlength{\tabcolsep}{5.2pt}
\renewcommand{\arraystretch}{1.12}
\resizebox{\textwidth}{!}{%
\begin{tabular}{@{}l*{6}{cc}@{}}
\toprule
Task
& \multicolumn{2}{c}{DP-T~\citep{diffusionpolicy}}
& \multicolumn{2}{c}{DP-C~\citep{diffusionpolicy}}
& \multicolumn{2}{c}{ACT~\citep{act}}
& \multicolumn{2}{c}{$\pi_{0.5}$~\citep{pi05}}
& \multicolumn{2}{c}{GR00T N1.5~\citep{grootn15}}
& \multicolumn{2}{c}{\method\ (Ours)} \\
\cmidrule(lr){2-3}\cmidrule(lr){4-5}\cmidrule(lr){6-7}
\cmidrule(lr){8-9}\cmidrule(lr){10-11}\cmidrule(lr){12-13}
& rand-obj & rand-full & rand-obj & rand-full
& rand-obj & rand-full & rand-obj & rand-full
& rand-obj & rand-full & rand-obj & rand-full \\
\midrule
Unlock iPad & 8.0 & 2.0 & \textbf{52.0} & 12.0 & 9.3 & 0.7 & 36.0 & 32.7 & 12.7 & 0.0 & 42.0 & \textbf{34.7} \\
Hanoi & 24.7 & 0.7 & 12.7 & 9.3 & 6.0 & 4.7 & 23.3 & \textbf{33.3} & 0.7 & 0.0 & \textbf{31.3} & 30.7 \\
Assembly & 4.7 & 0.0 & 3.3 & 0.0 & 0.0 & 0.0 & 2.7 & 0.7 & 0.7 & 1.3 & \textbf{7.3} & \textbf{2.0} \\
Microwave & 73.3 & 21.3 & 54.0 & 62.7 & 66.0 & 50.0 & 60.0 & 69.3 & 50.7 & 42.0 & \textbf{76.0} & \textbf{72.0} \\
Photograph & 56.7 & 7.3 & 24.0 & 8.7 & 7.3 & 3.3 & 54.7 & 23.3 & 40.7 & 18.7 & \textbf{57.3} & \textbf{32.0} \\
\midrule
\textbf{Avg.} & 33.5 & 6.3 & 29.2 & 18.5 & 17.7 & 11.7 & 35.3 & 31.9 & 21.1 & 12.4 & \textbf{42.8} & \textbf{34.3} \\
\bottomrule
\end{tabular}%
}
\end{table*}

\section{Discussion, Limitations, and Future Work}

We present \method, a vision-language-action framework that incorporates visual-effect prediction into action learning. By supervising intermediate action representations with spatial differences between current and post-action visual features, \method\ encourages the action expert to capture the visual consequences of demonstrated actions. We further extend the framework to bimanual manipulation through interleaved action tokens, Hand Identity embeddings, and Paired Action Refinement (PAR). Our evaluations across standard manipulation, distribution-shifted, and dexterous manipulation benchmarks demonstrate consistent improvements over existing approaches, highlighting the potential of visual-effect supervision for learning generalizable robot policies.

Our results suggest that predicting visual consequences can provide a complementary learning signal to conventional action supervision. Rather than directly generating future images, \method\ operates in a compact visual feature space and uses this prediction objective exclusively during training. This allows the model to learn action-related visual changes without introducing additional inference overhead. For bimanual manipulation, explicitly modeling interactions between the two hands further extends this approach to coordinated action generation. Together, these findings suggest that learning both action generation and its associated visual consequences can be a useful direction for developing more capable manipulation policies.

Despite these results, several challenges remain. First, the visual-effect targets are derived from observed transitions and may contain changes caused by camera motion, occlusion, or unrelated scene dynamics, rather than the demonstrated actions themselves. Improving the action sensitivity of visual-effect representations and their ability to capture fine-grained contact dynamics remains an important direction. Second, although PAR enables learned cross-hand interaction, it does not explicitly impose physical coordination or contact constraints. More structured representations of inter-hand dependencies could further improve bimanual manipulation. Finally, extending visual-effect supervision to more diverse environments, embodiments, and real-world manipulation tasks remains an important direction for future work.
\bibliographystyle{plainnat}
\newpage
\bibliography{references}
\clearpage
\onecolumn
\appendix
\section{Implementation Details}
\label{app:implementation}

\subsection{Model Configuration}

EffectVLA is initialized from the pretrained \base\ checkpoint and fine-tuned end-to-end. The visual-effect prediction branch shares the action expert with the policy and introduces an auxiliary supervision objective without changing the base action interface. Table~\ref{tab:config} summarizes the configurations used in our experiments.

\begin{table}[H]
\centering
\small
\setlength{\tabcolsep}{6pt}
\renewcommand{\arraystretch}{1.15}
\caption{Model configurations and training hyperparameters.}
\label{tab:config}
\begin{tabular}{p{0.22\textwidth}p{0.34\textwidth}p{0.34\textwidth}}
\toprule
Configuration & LIBERO / LIBERO-Plus & DexJoCo (Bimanual) \\
\midrule
Action horizon & 10 steps & 30 steps \\
Action tokens per chunk & 10 & 60 (30 per hand) \\
Action dimension & 32 & 44 valid dimensions \\
Target encoder & Frozen DINOv2 ViT-B/14 & Frozen DINOv2 ViT-B/14 \\
Target resolution & $8\times8\times768$ & $8\times8\times768$ \\
Temporal horizon embedding & $H=10$ & $H=30$ \\
Auxiliary noise level & $\mathcal{U}(0,0.25)$ & $\mathcal{U}(0,0.25)$ \\
Prefix KV cache & Detached & Detached \\
Effect loss weight & 0.3 & 0.3 \\
\bottomrule
\end{tabular}
\end{table}

\section{Ablation Studies}
\label{app:ablation}

\subsection{Effect Prediction Head}

\method{} is built upon the $\pi_{0.5}$ architecture, with the primary modification being the introduction of an auxiliary action-effect prediction objective. The original $\pi_{0.5}$ policy, which does not incorporate effect prediction, therefore serves as a natural ablation baseline for evaluating the contribution of the proposed supervision. Both models share the same pretrained initialization and action-generation architecture, and are evaluated under the same training and evaluation settings.

As shown in Tables~\ref{tab:libero}, \ref{tab:plus}, and \ref{tab:plus-zero-shot}, \method{} consistently outperforms $\pi_{0.5}$ across LIBERO and LIBERO-Plus. These results indicate that incorporating effect prediction into the action expert provides an effective auxiliary learning signal, improving manipulation performance and generalization under distribution shifts.

\subsection{Effect of Hidden-state Layer Selection}

We investigate the impact of hidden-state extraction locations on downstream policy performance. Specifically, we compare four configurations: the first and final layers of the action expert, the final layer of the VLM, and the intermediate action-expert layer adopted by \method. For the final action-expert layer, we use Layer 18.

\paragraph{LIBERO.}

All checkpoints are evaluated at training step 29,999, with 50 episodes per task and a replanning ratio of 5. Each suite contains 500 evaluation episodes. The overall success rate is calculated from the total number of successful episodes across all 2,000 evaluations. As shown in Table~\ref{tab:layer-libero}, the intermediate action-expert layer achieves the highest overall success rate of 97.8\%, outperforming the first action-expert layer, final action-expert layer, and final VLM layer by 2.1, 1.1, and 1.0 percentage points, respectively.

\begin{table}[H]
\centering
\small
\caption{LIBERO success rates using hidden states from different network layers (\%).}
\label{tab:layer-libero}
\setlength{\tabcolsep}{8pt}
\renewcommand{\arraystretch}{1.15}
\resizebox{0.75\textwidth}{!}{%
\begin{tabular}{lrrrrr}
\toprule
Feature Source & Spatial & Object & Goal & LIBERO-10 & Avg. \\
\midrule
Action Expert (First Layer) & \textbf{98.6} & 97.4 & 96.2 & 90.6 & 95.7 \\
Action Expert (Final Layer, L18) & 98.0 & \textbf{99.6} & 97.8 & 91.2 & 96.7 \\
VLM (Final Layer) & 98.0 & 98.8 & 97.2 & 93.0 & 96.8 \\
\midrule
\textbf{Action Expert (Intermediate, Ours)} & \textbf{98.6} & 99.4 & \textbf{99.0} & \textbf{94.0} & \textbf{97.8} \\
\bottomrule
\end{tabular}%
}
\end{table}

\paragraph{LIBERO-Plus.}

We further evaluate the selected representations under distribution shifts. Each perturbation score is averaged across the four LIBERO suites, and the final average is computed over the seven perturbation dimensions. As shown in Table~\ref{tab:layer-plus}, the intermediate action-expert representation achieves the highest average success rate of 86.6\%, outperforming the final action-expert layer (84.4\%) and the final VLM layer (80.9\%). While the final action-expert layer performs better on Camera and Robot, the intermediate representation achieves stronger overall performance across the perturbation dimensions.

\begin{table}[H]
\centering
\small
\caption{LIBERO-Plus success rates using hidden states from different network layers (\%).}
\label{tab:layer-plus}
\setlength{\tabcolsep}{5pt}
\renewcommand{\arraystretch}{1.15}
\resizebox{0.9\textwidth}{!}{%
\begin{tabular}{lcccccccc}
\toprule
Feature Source & Camera & Robot & Language & Light & Background & Noise & Layout & Avg. \\
\midrule
Action Expert (Final Layer, L18) & \textbf{76.1} & \textbf{77.4} & 80.6 & 93.3 & 91.3 & 86.1 & 86.2 & 84.4 \\
VLM (Final Layer) & 60.8 & 73.7 & 79.6 & 93.7 & \textbf{94.5} & 79.0 & 85.1 & 80.9 \\
\midrule
\textbf{Action Expert (Intermediate, Ours)} & 74.3 & 76.8 & \textbf{84.6} & \textbf{94.4} & \textbf{94.5} & \textbf{92.8} & \textbf{88.6} & \textbf{86.6} \\
\bottomrule
\end{tabular}%
}
\end{table}

\subsection{Bimanual Action Modeling Ablation}

We evaluate the effectiveness of structured bimanual
action modeling by comparing two action representations.
The flat baseline directly models the concatenated
44-dimensional bimanual action vector without PAR,
following the conventional DexJoCo action formulation.
In contrast, \method\ represents the two hands using
interleaved action tokens and applies PAR to jointly
refine their flow velocities.

As shown in Table~\ref{tab:bimanual_ablation},
the structured representation with PAR achieves
higher average success rates under both evaluation
settings, improving from 41.6\% to 42.8\% on
\texttt{rand-obj} and from 29.9\% to 34.3\% on
\texttt{rand-full}.
The larger improvement under \texttt{rand-full}
suggests improved robustness to additional
visual perturbations.

\begin{table}[H]
\centering
\caption{\footnotesize Ablation of bimanual action modeling on DexJoCo. Success rates (\%).}
\label{tab:bimanual_ablation}
\small
\setlength{\tabcolsep}{12pt}
\renewcommand{\arraystretch}{1.15}
\resizebox{0.7\textwidth}{!}{%
\begin{tabular}{lrrrr}
\toprule
& \multicolumn{2}{c}{Flat 44D}
& \multicolumn{2}{c}{Interleaved + PAR} \\
\cmidrule(lr){2-3}\cmidrule(lr){4-5}
Task & rand-obj & rand-full & rand-obj & rand-full \\
\midrule
Unlock iPad & 34.7 & 20.7 & \textbf{42.0} & \textbf{34.7} \\
Hanoi & 20.7 & 23.3 & \textbf{31.3} & \textbf{30.7} \\
Assembly & \textbf{7.3} & \textbf{2.0} & \textbf{7.3} & \textbf{2.0} \\
Microwave & \textbf{80.0} & \textbf{72.7} & 76.0 & 72.0 \\
Photograph & \textbf{65.3} & 30.7 & 57.3 & \textbf{32.0} \\
\midrule
\textbf{Avg.} & 41.6 & 29.9 & \textbf{42.8} & \textbf{34.3} \\
\bottomrule
\end{tabular}%
}
\end{table}

\section{Visualizing Predicted Action Effects}

To examine whether the action expert captures the visual consequences
of its actions, we visualize the effect head's predictions on five
demonstrated action chunks ($H=10$).
Given the action expert's hidden representations, the effect head
predicts the change in frozen DINOv2 features between the current
and future third-person observations, denoted by $\Delta\hat{z}$.

\begin{figure*}[t]
  \centering

  \captionsetup[subfigure]{font=footnotesize,skip=2pt}

  \begin{subfigure}{0.94\textwidth}
    \centering
    \includegraphics[
      width=\linewidth,
      height=0.125\textheight,
      keepaspectratio
    ]{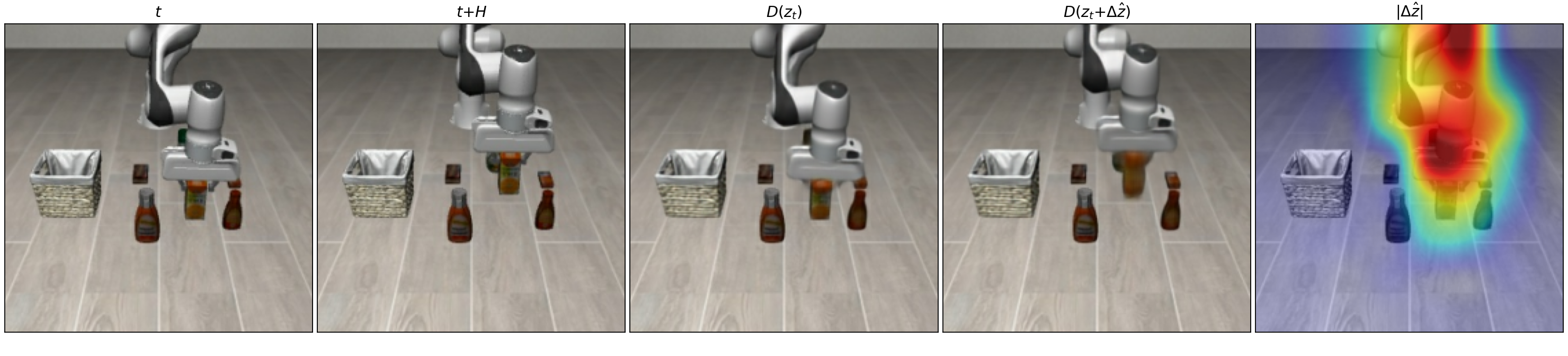}
    \caption{Orange juice into the basket.}
  \end{subfigure}

  \par\vspace{0.12em}

  \begin{subfigure}{0.94\textwidth}
    \centering
    \includegraphics[
      width=\linewidth,
      height=0.125\textheight,
      keepaspectratio
    ]{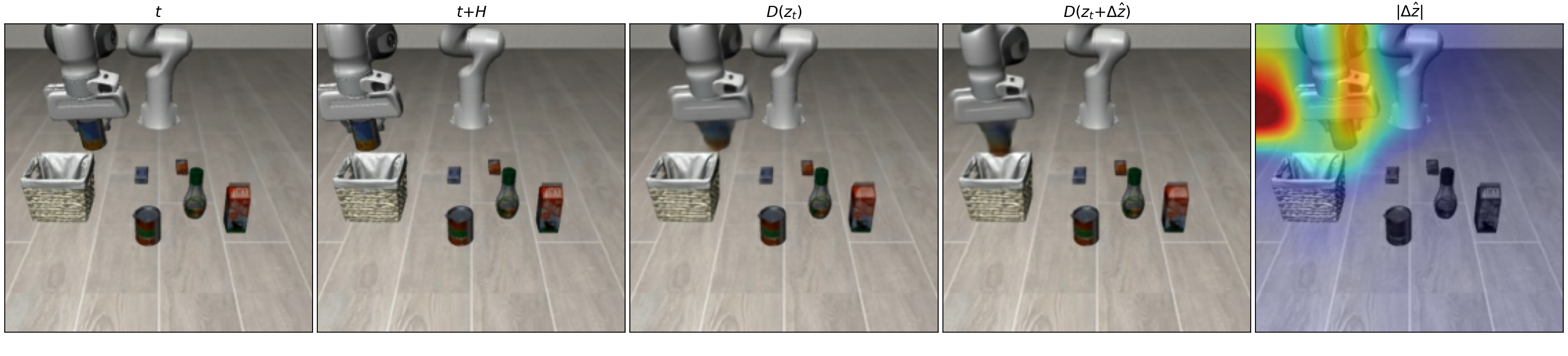}
    \caption{Alphabet soup into the basket.}
  \end{subfigure}

  \par\vspace{0.12em}

  \begin{subfigure}{0.94\textwidth}
    \centering
    \includegraphics[
      width=\linewidth,
      height=0.125\textheight,
      keepaspectratio
    ]{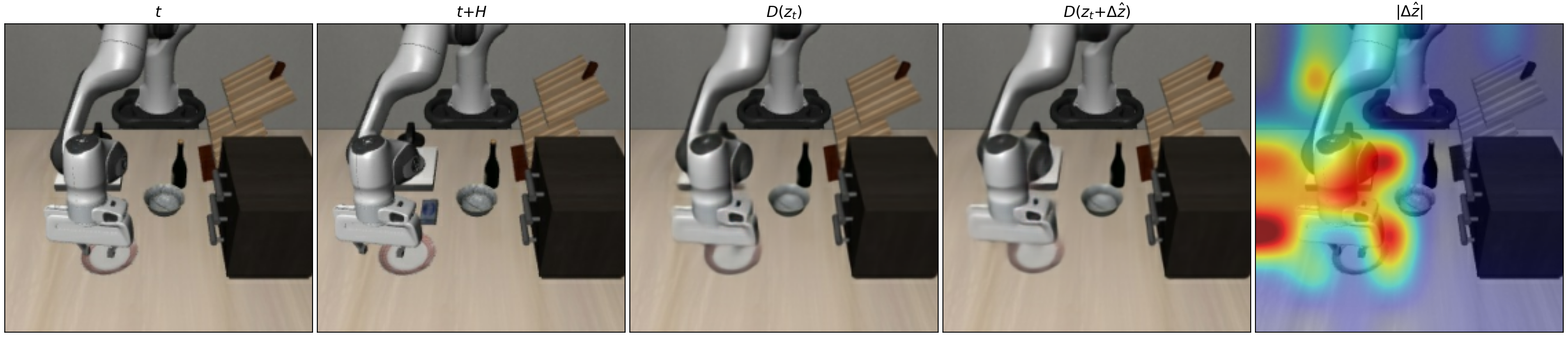}
    \caption{Push the plate toward the stove.}
  \end{subfigure}

  \par\vspace{0.12em}

  \begin{subfigure}{0.94\textwidth}
    \centering
    \includegraphics[
      width=\linewidth,
      height=0.125\textheight,
      keepaspectratio
    ]{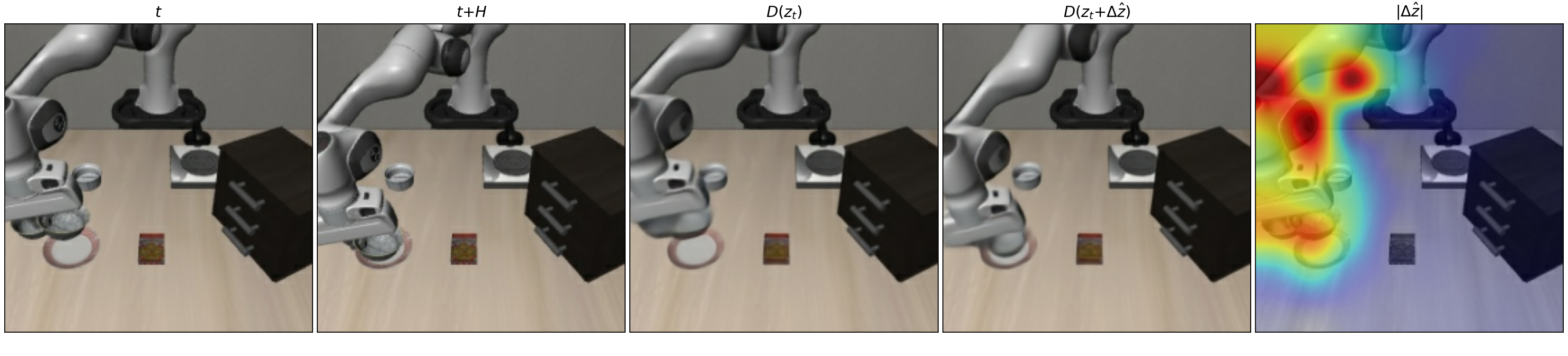}
    \caption{Place the black bowl onto the plate.}
  \end{subfigure}

  \par\vspace{0.12em}

  \begin{subfigure}{0.94\textwidth}
    \centering
    \includegraphics[
      width=\linewidth,
      height=0.125\textheight,
      keepaspectratio
    ]{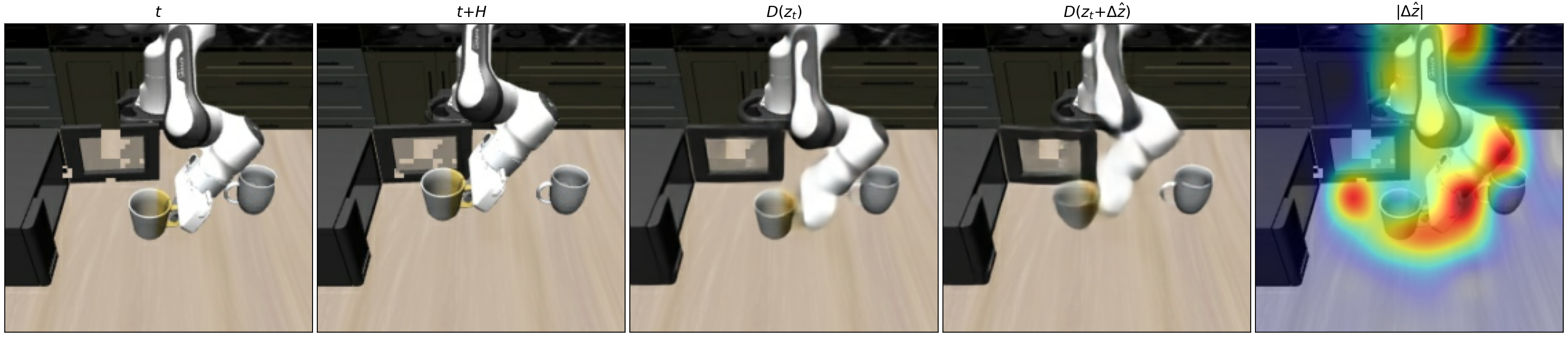}
    \caption{Place the mug into the microwave.}
  \end{subfigure}

  \caption{
    Qualitative visualization of predicted visual effects on
    demonstrated action chunks ($H=10$).
    Each row shows a short segment of the corresponding task.
    From left to right: the current observation at $t$,
    the observed future frame at $t+H$,
    the reconstructed current features $D(z_t)$,
    the decoded predicted future features
    $D(z_t+\Delta\hat{z})$,
    and the predicted feature-change magnitude
    $|\Delta\hat{z}|$ overlaid on the current frame.
    The magnitude maps highlight regions of predicted change,
    while the decoded predictions provide a coarse visualization
    of the resulting scene.
  }
  \label{fig:effect-readout}

\end{figure*}

Figure~\ref{fig:effect-readout} presents the predicted visual effects
alongside the corresponding observations.
The spatial magnitude of $\Delta\hat{z}$, overlaid on the frame at
time $t$, highlights regions associated with robot motion and
object interactions.
We further use a pixel decoder $D$ to visualize the predicted features.
The reconstruction $D(z_t)$ illustrates the decoder's ability to
recover the current scene, while $D(z_t+\Delta\hat{z})$ visualizes
the predicted feature state at $t+H$.
Although the decoded images lose some fine visual details, the
predictions broadly capture the observed changes in arm configuration
and object positions.
These results suggest that the action expert's representations encode
information about the short-horizon visual effects of the
demonstrated actions.

\end{document}